\documentclass[11pt]{article}
\PassOptionsToPackage{table}{xcolor}
\usepackage[preprint]{acl}
\usepackage{times}
\usepackage{latexsym}
\usepackage[T1]{fontenc}
\usepackage[utf8]{inputenc}
\usepackage{microtype}
\usepackage{amsmath,amssymb,booktabs,tabularx,array}
\usepackage{placeins}
\usepackage{tikz}
\usetikzlibrary{calc,arrows.meta}
\definecolor{gaincolor}{RGB}{0,105,40}
\definecolor{losscolor}{RGB}{155,40,40}
\definecolor{resultblue}{RGB}{233,240,248}
\newcommand{\gain}[2]{\ensuremath{#1_{\textcolor{gaincolor}{\scriptscriptstyle #2}}}}
\newcommand{\passat}{\mathrm{pass}@}
\newcommand{\allthree}{\mathrm{All3}}
\newcommand{\clip}{\operatorname{clip}}

\title{Learning to Revise When Updates Arrive Mid-Reasoning}
\author{
  Kaiwen Zhong \\
  Cornell University \\
  \mbox{\ttfamily\fontfamily{zi4}\selectfont kz388\symbol{64}cornell.edu}
  \And
  Yuchen Gao \\
  Cornell University \\
  \mbox{\ttfamily\fontfamily{zi4}\selectfont yg673\symbol{64}cornell.edu}
  \And
  Yilun Hua \\
  Cornell University \\
  \mbox{\ttfamily\fontfamily{zi4}\selectfont yilunhua\symbol{64}cs.cornell.edu}
}
\hypersetup{
  pdftitle={Learning to Revise When Updates Arrive Mid-Reasoning},
  pdfauthor={Kaiwen Zhong, Yuchen Gao, Yilun Hua}
}
\begin{document}
\maketitle

\begin{abstract}
Users often update the details of a request while a model is in the middle of producing a reasoning trace to solve it.
An update can invalidate parts of the reasoning the model has already done, requiring it to reflect what has changed while preserving what remains correct.
Recent work shows that such interruptions and request updates substantially degrade model performance, even though the model can solve the updated request if it is given upfront.
We extend the prior work's evaluation with new protocols for in-depth analysis and present a method to improve this ability through training.
Our training uses an automated pipeline to synthesize training data, where a model needs to revise the parts of its reasoning invalidated by information updates while preserving the useful content of the reasoning.
We then design reinforcement learning rewards to separately credit such revision and preservation. Our training brings significant and generalizable improvement to the model's robustness to updates, with accuracy gains of 4.1--8.6 percentage points on new datasets outside of the training domain.

\end{abstract}

\section{Introduction}
\label{sec:intro}
While a language model is producing its long reasoning trace, the user may interrupt it to update information in the problem, such as revising a numerical value or changing a constraint.
Such updates can invalidate some reasoning steps and conclusions while leaving others intact.
Changing a transaction amount, for example, affects the balance of one account but should leave unrelated accounts unchanged.
Any subsequent calculation that uses the old amount must also be updated.
We study how to elicit this behavior through training on synthetic data and reinforcement learning.

Prior work has identified update-driven interruptions as a challenge for reasoning models: strong performance on a fixed problem does not ensure reliable adaptation when its information changes during reasoning \citep{wu2026interruptible}.
For example, a model may solve a problem accurately when given the updated information from the outset, yet struggle to incorporate the same update after reasoning about the original problem.
This gap motivates a direct comparison between training a model to continue after an update and training it to solve the updated problem from scratch.

\begin{figure*}[t]
\centering
\includegraphics[width=\linewidth]{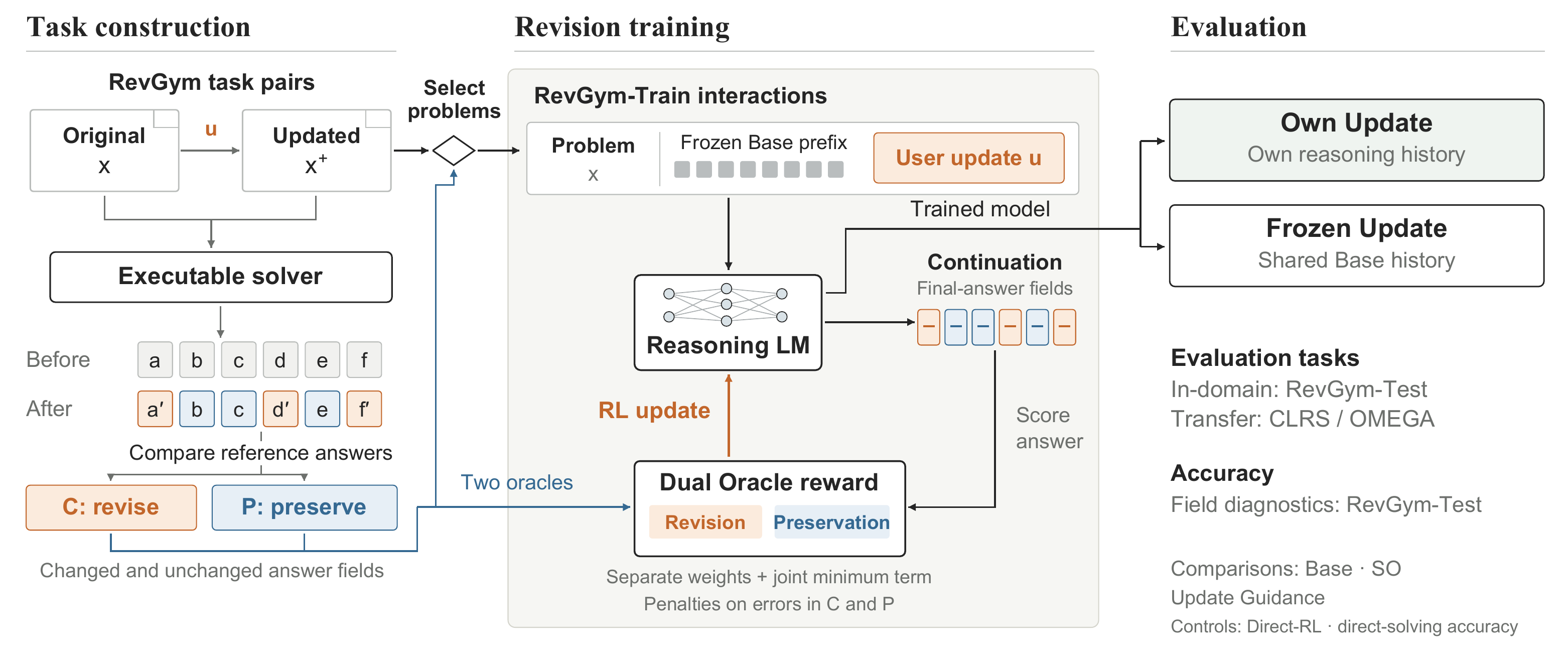}
\caption{Overview of the main training and evaluation design.
\textbf{Left:} executable solvers provide reference answers before and after an update, identifying changed fields $\mathcal C$ and preserved fields $\mathcal P$. \texttt{Base}-model continuations are checked against both references to select RevGym-Train problems (Section~\ref{sec:selection}).
\textbf{Center:} the model samples new continuations from an original problem, a frozen \texttt{Base} reasoning prefix, and the user update. \texttt{Dual Oracle} scores the final-answer fields with separate revision and preservation weights, a joint minimum term, and field-error penalties. Reference answers supply supervision, not model inputs.
\textbf{Right:} evaluation tests own-history and shared-history updates on RevGym-Test and on transfer problems. \texttt{Direct-RL} and direct-solving accuracy serve as auxiliary controls. Field diagnostics are reported on valid RevGym-Test outputs.}
\label{fig:contribution-overview}
\end{figure*}

We introduce a training framework for handling mid-reasoning updates, together with a more fine-grained evaluation protocol than prior work \citep{wu2026interruptible}.
We construct problems with structured answers and automatically computable reference answers before and after an information update.
Comparing these references identifies which answer components must change and which should remain correct, making both revision and preservation verifiable (Section~\ref{sec:tasks}).
We turn these problems into training interactions by interrupting the model's reasoning and introducing the update as a new user message.
The specific task format we propose makes it easy to automatically build training instances that expose model failures (Section~\ref{sec:selection}). We use these two reference answers as oracles in a \texttt{Dual Oracle} (\texttt{DO}) reward that separately scores revision and preservation (Section~\ref{sec:rewards}; Figure~\ref{fig:contribution-overview}). Evaluation shows that this training on our synthetic tasks brings generalizable benefits.

Inspired by ledger-based state tracking in Ledger-QA \citep{zhang2026remember} and task cancellation and rescheduling in PM-Bench \citep{liu2026pmbench}, we construct RevGym, a suite of account-balance and booking-schedule tasks with automatically verifiable answers.
We evaluate update handling on new RevGym problems and its transfer to algorithmic and mathematical tasks.
We evaluate models both when continuing their own reasoning and when responding to updates under shared reasoning histories. For structured answers, field-level scoring reveals partial revisions that whole-answer accuracy alone cannot distinguish.

On Ministral-3B, when the model continues its own interrupted reasoning, our approach improves accuracy over the untrained model by 24.3 percentage points within the training domain and by 4.1--8.6 points on the two transfer benchmarks (Table~\ref{tab:prompt}).
It also exceeds the strongest evaluated baseline on each benchmark by 1.8--3.8 percentage points.
Controlled comparisons further show that stronger direct-solving performance alone does not explain the gains after an update.
Compared with a \texttt{Single Oracle} reward that evaluates all answer components uniformly, \texttt{DO} further improves accuracy on RevGym-Test and CLRS (Table~\ref{tab:oracle}). On RevGym-Test, it also improves correctness on both components that must change and those that must remain unchanged (Appendix~\ref{app:fields}).

Overall, we propose a framework for training reasoning models to handle interruptions that convey information updates, by designing new synthetic tasks and reward functions to target both reasoning revision and preservation. We also propose a diagnostic evaluation protocol for generalization and error analysis, showing the failures of off-the-shelf reasoning models and our method's effectiveness in addressing these failures.

\noindent Our code is available at\\
\href{https://github.com/Kaiwen-CT/RevGym}{\nolinkurl{https://github.com/Kaiwen-CT/RevGym}}.

\begin{table*}[t]
\centering\footnotesize
\caption{\textbf{Main result.} Accuracy after an update (\%, Ministral-3B). Trained models use Own Update, continuing their own interrupted reasoning histories. For training inputs, $x^+$ is the updated problem, prefix denotes retained reasoning in the original problem context, and $u$ is the user update. RevGym-Test tests the training domain; CLRS and OMEGA test transfer. All rows continue the interrupted reasoning. Dashes indicate no additional training, so training inputs and rewards are not applicable. Subscripts are percentage-point gains over \texttt{Base}; values are rounded to two decimal places, and best per column is bold. \texttt{Base} uses Base Update. $\dagger$\texttt{Update Guidance} evaluates the \texttt{Base} model with \texttt{Base}-generated histories. Results under both Frozen Update and Own Update appear in Section~\ref{sec:results} and Tables~\ref{tab:arms} and~\ref{tab:full-ministral}.}
\label{tab:prompt}
\setlength{\tabcolsep}{2pt}
\begin{tabularx}{\textwidth}{lXX*{3}{>{\raggedleft\arraybackslash}X}}\toprule
& \multicolumn{2}{c}{Training} & \multicolumn{3}{c}{Accuracy (\%)} \\
\cmidrule(lr){2-3}\cmidrule(lr){4-6}
Method & Input & Reward & RevGym-Test & CLRS & OMEGA \\ \midrule
Base & -- & -- & 31.00 & 29.22 & 21.69 \\
Update Guidance$^\dagger$ & -- & -- & \gain{34.04}{+3.04} & \gain{30.31}{+1.09} & \gain{22.50}{+0.81} \\
Direct-RL & $x^+$ only & DO & \gain{47.92}{+16.92} & \gain{36.04}{+6.82} & \gain{22.03}{+0.35} \\
SO & prefix $+u$ & SO & \gain{51.46}{+20.46} & \gain{34.53}{+5.31} & \gain{23.31}{+1.63} \\
\rowcolor{resultblue}\textbf{DO (ours)} & prefix $+u$ & DO & \gain{\textbf{55.25}}{+24.25} & \gain{\textbf{37.81}}{+8.59} & \gain{\textbf{25.76}}{+4.07} \\
\bottomrule\end{tabularx}
\end{table*}

\section{Related Work}

\paragraph{Reasoning with changing information.}
Prior work studies information changes at different stages of an interaction.
\citet{laban2025lost} study instructions revealed across conversation turns, while \citet{tack2026evolving} study revisions and task switches and also demonstrate gains from outcome-reward reinforcement learning.
InterruptBench evaluates changing user goals during web navigation \citep{zou2026interruptbench}.
Most closely related, \citet{wu2026interruptible} introduce updates into unfinished reasoning and propose prompt guidance to help models incorporate them.
We build on this setting by training models to continue reasoning after an update changes the problem.

\paragraph{Learning revision and interaction.}
Revision can be encouraged through feedback or learned through interaction.
Self-Refine and Reflexion use feedback and repeated attempts to improve outputs \citep{madaan2023selfrefine,shinn2023reflexion}.
RISE and SCoRe train models to improve successive responses to a fixed task \citep{qu2024rise,kumar2025score}, while CollabLLM and PIR train collaboration and clarification with users \citep{wu2025collabllm,chen2026pir}.
SCoRe's single-turn training ablation shows that improving initial answers need not improve subsequent self-correction.
Our \texttt{Direct-RL} comparison tests whether practicing continuation after an update improves performance beyond training to solve the updated problem directly (Section~\ref{sec:setup}).

\paragraph{Revision and preservation.}
New information can change some conclusions while leaving others valid.
Belief-R evaluates whether models update or maintain a conclusion after receiving additional premises \citep{wilie2024belief}.
To encourage improvement with limited changes, \citet{welleck2023selfcorrect} train a separate corrector using output pairs selected for both quality gains and similarity to the original output.
In our setting, preservation concerns answer components whose correct values remain unchanged after an information update.
\texttt{Dual Oracle} identifies these components by comparing original and updated reference answers, then separately rewards revision and preservation within the same answer.

\section{Problem Formulation}
\label{sec:problem}

We study how a language model responds when a user updates information in a problem after reasoning has begun but before the model produces a final answer.
The model needs to proceed with the solution based on the update and provide a new, complete answer to the updated problem.

Let $x$ denote the original problem, $u$ the user's update, and $x^+$ the updated problem. The reasoning retained prior to the interruption is denoted as $h_\rho$, where $\rho$ represents the proportion of the original reasoning preserved. The model receives the original problem, the existing reasoning, and the user's update to generate a continuation $y$, which includes the complete answer to the updated problem.

We use accuracy after an update to measure whether the model provides a fully correct answer. For answers consisting of multiple parts, we also separately verify whether the parts that should change are updated correctly and whether the unaffected parts remain correct. These sub-metrics help us understand whether the model's errors come from a failure to modify the content correctly or a failure to maintain the correctness of the other parts.

\section{Method}
\label{sec:method}
We train models to incorporate user updates into ongoing reasoning and produce correct answers to the updated problems.
To provide verifiable training signals, we construct tasks whose answers can be computed automatically, then turn them into interactions in which an update arrives after reasoning has begun.
We select training examples from these interactions and use reinforcement learning to improve the model's response to the update.

\subsection{Constructing a revision task with two oracles}
\label{sec:tasks}
To train models to handle updates, we construct problems that require the model to know which results should change and which should remain unchanged.
We construct programmatically verifiable problems with structured, multi-component answers.
Each problem is designed so that an update changes some answer components while leaving others unaffected.
An executable solver computes the complete answer before and after the update, identifying both the components that require revision and those that should be preserved.
This structure provides supervision for both behaviors within the same RevGym task.

\begin{figure*}[t]
\centering
\includegraphics[width=\linewidth]{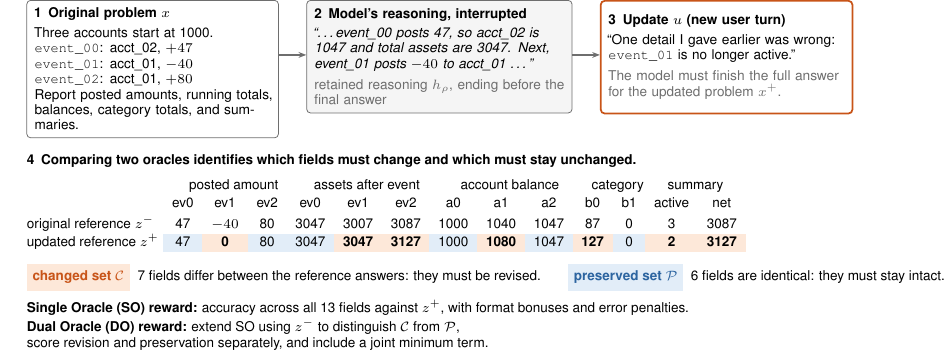}
\caption{A revision task from RevGym-Train. The model has partly solved an event ledger (1--2) when the user retracts one event (3). Running the task's solver on the original and updated problems gives two reference answers (4). Comparing them identifies the changed set, including downstream consequences of the edit, and the preserved set of fields whose values remain identical. The \texttt{DO} reward uses this partition; the \texttt{SO} reward uses only $z^+$.}
\label{fig:example}
\end{figure*}

For the original problem $x$ and the updated problem $x^+$, the program produces correct answers $z^-$ and $z^+$, respectively.
We call these reference answers \emph{oracles}.
Each answer consists of named fields indexed by $\mathcal K$.
We divide the fields into two sets according to whether their correct values change:
\begin{equation}
\mathcal C=\{j\in\mathcal K:z^-_j\ne z^+_j\},
\qquad
\mathcal P=\mathcal K\setminus\mathcal C.
\end{equation}
We call $\mathcal C$ the \emph{changed fields}, whose correct values change after the update, and $\mathcal P$ the \emph{preserved fields}, whose correct values remain unchanged.
This distinction also captures the consequences of an update beyond the information directly changed by the user.
For example, removing a transaction changes both the affected account's balance and the total balance, while leaving other accounts unchanged (Figure~\ref{fig:example}).
The two reference answers are used only to compute rewards and verify outputs; neither is provided to the model.
Appendix~\ref{app:task-construction} describes the task rules and answer fields.

\paragraph{Constructing interrupted reasoning.}
We first let the base model solve the original problem in its native reasoning format.
We then retain part of its reasoning before the final answer and mark the attempt as interrupted.
The target retention ratio is $\rho\in\{0.3,0.5,0.7\}$ of the tokens in the original reasoning trace, ending before the final answer.
Next, we add the update as a new user message.
The training input contains the system instruction, the original problem, the retained reasoning, and the user's update.
The model continues from this input and must provide the complete answer to the updated problem.
The reasoning prefix remains fixed during training.

\subsection{Error-targeted selection}
\label{sec:selection}
Not every generated problem provides a useful training signal. Some are already easy for the base model, while others mainly produce ordinary calculation errors. We select examples that expose difficulties in handling updates, particularly cases where changed fields are incorrect but preserved fields are mostly correct.

For each candidate problem and interruption point, we sample eight continuations from the base model and compare their final answers with both reference answers.
We focus on responses that still use outdated values.
We select problems with responses that retain outdated values in changed fields while keeping preserved fields largely correct.
We also admit other errors in changed fields when preserved fields meet a stricter correctness threshold.
Appendix~\ref{app:selection} details the automatic selection criteria and a small-scale manual review.

Our data synthesis and \texttt{Dual Oracle} (\texttt{DO}) reward are designed together to train models to revise changed fields while keeping preserved fields correct.
The synthesized tasks make both behaviors verifiable; selection identifies examples that expose update-handling failures, and the \texttt{DO} reward provides separate learning signals for revision and preservation (Section~\ref{sec:rewards}).
We exclude groups in which malformed answers or answers with severely incorrect preserved fields would receive above-average rewards, so that training does not encourage these errors.
We require a gap between the \texttt{DO} reward and a uniform-field reward used for data selection (Appendix~\ref{app:selection}): preserved fields usually outnumber changed fields, so uniform accuracy under-penalizes a response that keeps every outdated value.

The 960 selected RevGym problems form RevGym-Train, the shared training pool for all main Ministral runs.
The appendix provides the selection criteria, thresholds, and pool composition.

\subsection{Rewards}
\label{sec:rewards}
We compare two rewards computed from the final answer: \texttt{Single Oracle} (\texttt{SO}) evaluates all fields uniformly, while \texttt{Dual Oracle} (\texttt{DO}) evaluates revision and preservation separately.
The model returns its complete answer as a JSON object, with one named field for each required answer component.
Let $\hat z$ denote the parsed answer, $\mathcal K$ the expected field set, and $z^+$ the reference answer to the updated problem.
A field is correct if its value matches the reference; missing fields count as incorrect.

Below, we compare the field-level scores for valid answers.
Both rewards also encourage valid, complete output structure and give the highest reward to an exactly correct answer.
These shared rules, invalid-output handling, and the full fixed configuration are specified in Appendix~\ref{app:reward}.

\paragraph{\texttt{Single Oracle} (\texttt{SO}).}
\texttt{SO} treats all expected answer fields equally.
Let $a$ be the fraction of fields in $\mathcal K$ whose values match $z^+$.
Its field-level score rewards correct fields and penalizes incorrect ones:
\begin{equation}
g_{\mathrm{SO}}=w a-\lambda(1-a).
\label{eq:single-core}
\end{equation}
Here, $w$ weights field accuracy and $\lambda$ weights the fraction of incorrect fields.
Computing \texttt{SO} requires only the updated reference answer.

\paragraph{\texttt{Dual Oracle} (\texttt{DO}).}
\texttt{DO} additionally uses the original reference answer $z^-$ to distinguish the changed fields $\mathcal C$ from the preserved fields $\mathcal P$ (Section~\ref{sec:tasks}).
Let $a_C$ and $a_P$ be the fractions of fields matching $z^+$ within these two sets, respectively.
\texttt{DO} scores the sets separately and includes a joint minimum term that rewards improving the less accurate set:
\begin{align}
g_{\mathrm{DO}}
={}&\alpha a_C+\beta a_P+\gamma\min(a_C,a_P)\nonumber\\
&-\lambda_C(1-a_C)-\lambda_P(1-a_P).
\label{eq:dual-core}
\end{align}
The weights $\alpha$ and $\beta$ apply to revision and preservation accuracy, and $\gamma$ weights the lower of the two accuracies.
The weights $\lambda_C$ and $\lambda_P$ penalize the error fractions on changed and preserved fields, respectively.
Keeping an outdated value and producing another incorrect value incur the same changed-field penalty.

When both field sets are nonempty, $a=\pi a_C+(1-\pi)a_P$, where $\pi=|\mathcal C|/|\mathcal K|$.
\texttt{SO} therefore aggregates correctness according to field counts.
\texttt{DO} assigns explicit weights to revision and preservation, making their relative importance a reward-design choice.

\subsection{Optimization}
We train LoRA adapters \citep{hu2022lora} with GRPO-style optimization \citep{shao2024deepseekmath} using the rewards above.
We apply LoRA only to the attention query, key, value, and output projections, keeping all original model parameters frozen.
For each training input, we sample eight continuations and score their final answers.
Each continuation receives an advantage $A_i=r_i-\bar r$, where $\bar r$ is the mean reward for that input.
The update therefore favors continuations that score above the group's mean and discourages those that score below it.

Section~\ref{sec:setup} describes the training variants, and Appendix~\ref{app:optimization} gives the optimization details and hyperparameters.

\section{Experimental Setup}
\label{sec:setup}
We evaluate whether revision training improves responses to mid-reasoning updates, transfers across tasks, and adds value beyond directly optimizing the model's reasoning capability.
Our main experiments use Ministral-3-3B-Reasoning.
A supporting Qwen3.5-4B experiment, with its own training recipe and evaluation datasets, is described in Appendices~\ref{app:training} and~\ref{app:full}.

\paragraph{Evaluation tasks.}
RevGym-Test contains 800 independently generated account-balance and booking-schedule problems from the same task families as RevGym-Train, providing an in-domain test set.
Test problems are not filtered by model correctness.
For transfer, we adapt CLRS \citep{velickovic2022clrs} and OMEGA \citep{sun2025omega} tasks to include mid-reasoning updates, with exact answer verifiers.
CLRS contains 160 problems from five algorithm families; OMEGA contains 144 from three mathematical families.
CLRS answers can be vectors, matrices, or scalars, whereas all three OMEGA tasks have scalar answers.
All Ministral variants are evaluated on the same test set for each benchmark, with transfer difficulty calibrated using only \texttt{Base} (Appendix~\ref{app:calibration}).

\paragraph{Evaluation conditions.}
Our primary condition, \emph{Own Update}, evaluates the full interaction: each model receives an update during its own reasoning and continues from that history.
For the untrained \texttt{Base} model, Own Update is called \emph{Base Update}.
Table~\ref{tab:prompt} compares trained models with this baseline.
\emph{Frozen Update} gives trained models the same interrupted \texttt{Base} histories, comparing their responses to updates while holding prior reasoning fixed.
Base Update serves as the baseline for both conditions; the same result is reported in both the Frozen and Own columns of Table~\ref{tab:arms}.
\emph{Direct} presents the updated problem $x^+$ without earlier reasoning or an update turn, measuring direct-solving ability as an auxiliary control for the comparison in Section~\ref{sec:directrl}.
Table~\ref{tab:conditions} summarizes the conditions; interruption and sampling details appear in Appendix~\ref{app:sampling}.

\begin{table}[t]
\centering\small
\caption{Update evaluation conditions and the auxiliary Direct control. $\pi_0$ is the untrained model and $\pi_\theta$ a trained model.}
\label{tab:conditions}
\begin{tabularx}{\columnwidth}{@{}lX@{}}\toprule
Condition & Input and policy \\ \midrule
Direct & $\pi_0$ or $\pi_\theta$ solves $x^+$ directly. \\
Base Update & Own Update for $\pi_0$: it continues its own history after $u$. \\
Frozen Update & $\pi_\theta$ continues the same history as Base Update. \\
Own Update & $\pi_0$ or $\pi_\theta$ continues its own history after $u$. \\
Update Guidance & Base Update with a fixed update reminder. \\
\bottomrule\end{tabularx}
\end{table}

\paragraph{Training comparisons.}
We compare \texttt{Base} with \texttt{SO}, \texttt{DO}, and \texttt{Direct-RL}.
The trained variants use RevGym-Train and share the same setup except for the following:
\texttt{SO} and \texttt{DO} use the same interrupted inputs and differ in reward design (Section~\ref{sec:rewards}).
\texttt{Direct-RL} uses the \texttt{DO} reward but receives updated problems directly, testing the benefit of practicing revision after updates within ongoing reasoning.
Training configurations are given in Appendix~\ref{app:optimization}.

\paragraph{Prompting baseline.}
On RevGym-Test, CLRS, and OMEGA, \texttt{Update Guidance} uses a user-turn adaptation of the prompt guidance from \citet{wu2026interruptible}, asking \texttt{Base} to update its reasoning using the new information.
It uses the same interrupted histories as Base Update, allowing us to measure how much explicit update instructions improve revision accuracy without additional training.
The prompt and matched generation settings are given in Appendix~\ref{app:prompting}.

\paragraph{Metrics.}
Our primary metric is average accuracy (Avg).
A response counts as correct only when its entire final answer is correct.
We also report pass@3, which measures success in at least one of three attempts, and All3, which measures success in all three \citep{chen2021code,yao2024tau}.
We report 95\% bootstrap intervals for Avg and paired differences, resampling at the problem level.
Metric estimators and uncertainty calculations appear in Appendices~\ref{app:metrics} and~\ref{app:uncertainty}.

\paragraph{Field-level diagnostics.}
On RevGym-Test, we measure correctness separately on the changed and preserved fields defined in Section~\ref{sec:tasks}.
For each response, changed-field accuracy is the fraction of changed fields that match the updated oracle, and preserved-field accuracy is the corresponding fraction among preserved fields.
These metrics assess whether the model revises changed fields correctly and keeps preserved fields correct, respectively.
We average these fractions over responses with a successfully parsed final JSON object, counting missing fields as incorrect.
Output validity rates and additional diagnostics are reported in Appendix~\ref{app:fields}.

\section{Results}
\label{sec:results}

\subsection{Revision training improves accuracy across domains}
\begin{figure*}[!t]
\centering
\includegraphics[width=\linewidth]{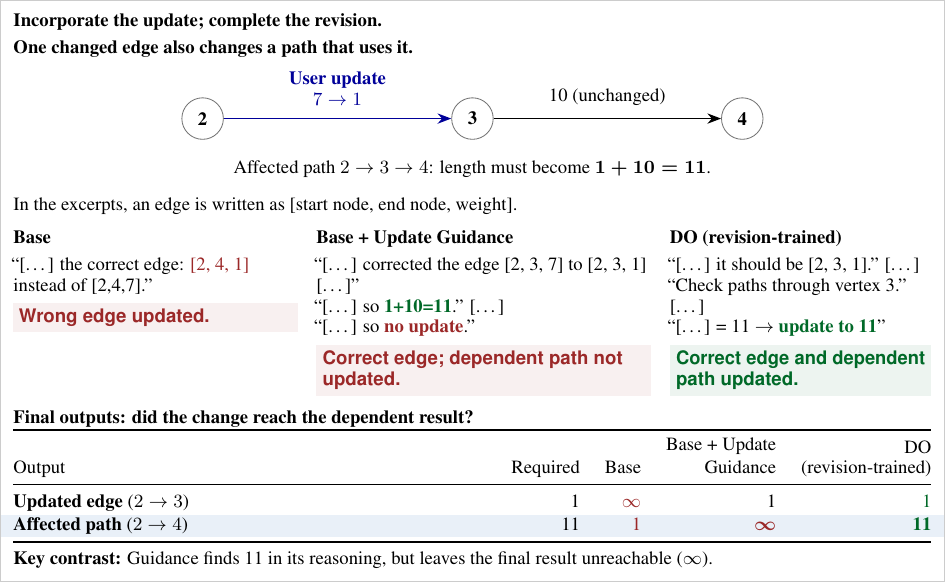}
\caption{A selected Floyd--Warshall case (CLRS Frozen Update, interruption ratio 0.5), with the same problem, history, and sampling settings/seed. Only the relevant path is drawn. \texttt{Update Guidance} adds an explicit reminder to revise the reasoning. Quotes retain original wording; [\ldots] marks omissions. Boxes are explanatory annotations. The table shows shortest-path lengths from the final answers; required values are oracle values. \texttt{Base} incorrectly sets $2\to4$ to 1 and removes the original $2\to3$ edge, yielding an unreachable $2\to3$ entry in its final answer.
}
\label{fig:guidance-example}
\end{figure*}

Revision training substantially improves accuracy, allowing models to continue their interrupted reasoning.
Under Own Update, our main method (\texttt{DO}) raises accuracy on RevGym-Test from 31.0\% to 55.3\%, a gain of 24.3 percentage points.
The gains extend beyond the training domain, reaching 8.6 points on CLRS and 4.1 points on OMEGA (Table~\ref{tab:prompt}).
Training on account-balance and booking-schedule tasks thus improves responses to updates on algorithmic and mathematical problems as well.

The gains also persist under shared histories and exceed those from prompting baselines that rely on explicit update instructions.
Under Frozen Update, \texttt{DO} improves accuracy over \texttt{Base} by 15.8 points on RevGym-Test, 7.0 on CLRS, and 3.7 on OMEGA (Table~\ref{tab:arms}).
By comparison, \texttt{Update Guidance} improves \texttt{Base} accuracy by 3.0 points on RevGym-Test, 1.1 on CLRS, and 0.8 on OMEGA; \texttt{DO} under Frozen Update uses the same histories and achieves higher Avg on all three datasets, as well as higher pass@3 and All3 on CLRS and OMEGA (Appendix~\ref{app:prompt-results}).

Figure~\ref{fig:guidance-example} illustrates an incomplete revision despite explicit guidance.
On the same interrupted Floyd--Warshall problem, \texttt{Base} applies the update to the wrong edge.
\texttt{Update Guidance} identifies the correct edge and revises four affected distances, but leaves the fifth unreachable: it computes the candidate path length of 11, then checks the wrong intermediate vertex and fails to retain the computed value.
\texttt{DO} performs the missing relaxation and returns the correct distance matrix.
This selected continuation illustrates the distinction between acknowledging an update and completing its dependent revisions.

The supporting Qwen3.5-4B experiment shows the same direction of improvement over \texttt{Base}: Avg, pass@3, and All3 increase on both transfer datasets under Own Update and Frozen Update (Appendix~\ref{app:full}).

\begin{table*}[t]
\centering\small
\caption{Avg accuracy (\%) of each method under direct solving and the two update conditions (Frozen Update and Own Update). `\texttt{Base}' denotes the off-the-shelf model before our post-training. Subscripts are differences from Base Direct for Direct and from Base Update for Frozen and Own. Frozen and Own abbreviate Frozen Update and Own Update. For \texttt{Base}, Frozen and Own show the same Base Update result: \texttt{Base} continues its own history, providing the shared baseline for both comparisons. \texttt{Direct-RL} trains on the same problems and reward as \texttt{DO} but without prefixes or updates.}
\label{tab:arms}
\footnotesize
\newlength{\armsgainwidth}
\settowidth{\armsgainwidth}{$\scriptscriptstyle+00.00$}
\renewcommand{\gain}[2]{\ensuremath{#1_{\makebox[\armsgainwidth][l]{$\scriptscriptstyle\textcolor{gaincolor}{#2}$}}}}
\setlength{\tabcolsep}{0.8pt}
\renewcommand{\arraystretch}{1.15}
\begin{tabular*}{\textwidth}{@{}l@{\hspace{8pt}\extracolsep{\fill}}ccccccccc@{}}\toprule
Method & \multicolumn{3}{c}{RevGym-Test} & \multicolumn{3}{c}{CLRS} & \multicolumn{3}{c}{OMEGA} \\ \cmidrule(lr){2-4}\cmidrule(lr){5-7}\cmidrule(lr){8-10}
& Direct & Frozen & Own & Direct & Frozen & Own & Direct & Frozen & Own \\ \midrule
Base & \gain{51.38}{} & \gain{31.00}{} & \gain{31.00}{} & \gain{66.56}{} & \gain{29.22}{} & \gain{29.22}{} & \gain{81.60}{} & \gain{21.69}{} & \gain{21.69}{} \\
Direct-RL & \gain{73.50}{+22.12} & \gain{38.83}{+7.83} & \gain{47.92}{+16.92} & \gain{75.16}{+8.59} & \gain{33.07}{+3.85} & \gain{36.04}{+6.82} & \gain{89.93}{+8.33} & \gain{22.27}{+0.58} & \gain{22.03}{+0.35} \\
SO & \gain{63.50}{+12.12} & \gain{43.38}{+12.38} & \gain{51.46}{+20.46} & \gain{69.53}{+2.97} & \gain{33.54}{+4.32} & \gain{34.53}{+5.31} & \gain{86.46}{+4.86} & \gain{23.49}{+1.80} & \gain{23.31}{+1.63} \\
DO (ours) & \gain{69.88}{+18.50} & \cellcolor{resultblue}\gain{46.75}{+15.75} & \cellcolor{resultblue}\gain{55.25}{+24.25} & \gain{72.03}{+5.47} & \cellcolor{resultblue}\gain{36.20}{+6.98} & \cellcolor{resultblue}\gain{37.81}{+8.59} & \gain{90.28}{+8.68} & \cellcolor{resultblue}\gain{25.35}{+3.66} & \cellcolor{resultblue}\gain{25.76}{+4.07} \\
\bottomrule\end{tabular*}
\end{table*}

\subsection{Revision gains extend beyond direct-solving improvements}
\label{sec:directrl}

Stronger direct-solving performance alone does not explain \texttt{DO}'s update accuracy.
\texttt{Direct-RL} achieves higher Direct accuracy than \texttt{DO} on RevGym-Test and CLRS and comparable accuracy on OMEGA, yet \texttt{DO} exceeds it under Own Update by 7.3, 1.8, and 3.7 percentage points, respectively (Table~\ref{tab:arms}).
Because the two methods train on the same problems with the same reward, this contrast supports the value of practicing revision after updates within ongoing reasoning.

The advantage remains when the preceding history is held fixed.
Under Frozen Update, \texttt{DO} exceeds \texttt{Direct-RL} by 7.9 points on RevGym-Test and 3.1 points on both CLRS and OMEGA, with paired 95\% confidence intervals excluding zero in all three domains (Table~\ref{tab:directrl}).
This comparison shows better responses to updates even when both models receive exactly the same interrupted reasoning.
\texttt{DO} also achieves these gains with fewer generated training tokens: 32.6M versus 69.4M for \texttt{Direct-RL} (Appendix~\ref{app:optimization}).

\subsection{Dual-oracle rewards improve revision and preservation}

Separately rewarding revision and preservation improves accuracy over \texttt{SO} on RevGym-Test and CLRS (Section~\ref{sec:rewards}).
Under Own Update, \texttt{DO} exceeds \texttt{SO} by 3.8 points on RevGym-Test, 3.3 on CLRS, and 2.4 on OMEGA (Table~\ref{tab:oracle}).
The same ordering holds under Frozen Update; paired 95\% confidence intervals exclude zero for both conditions on RevGym-Test and CLRS (Appendix~\ref{app:reward-results}).
The gains also extend to consistency across attempts, including a 5.3-point improvement in CLRS Own Update All3; full results appear in Appendix~\ref{app:full}.

\begin{table}[t]
\centering\small
\caption{\texttt{SO} and \texttt{DO} on update tasks (Ministral). Avg and All3 in \%. Frozen and Own abbreviate Frozen Update and Own Update.}
\label{tab:oracle}
\setlength{\tabcolsep}{2.5pt}
\begin{tabular*}{\columnwidth}{@{\extracolsep{\fill}}llrrrr@{}}\toprule
& & \multicolumn{2}{c}{Frozen} & \multicolumn{2}{c}{Own} \\ \cmidrule(lr){3-4}\cmidrule(lr){5-6}
Domain & Reward & Avg & All3 & Avg & All3 \\ \midrule
RevGym-Test & SO & 43.38 & -- & 51.46 & -- \\
RevGym-Test & DO & \textbf{46.75} & -- & \textbf{55.25} & -- \\
CLRS & SO & 33.54 & 9.79 & 34.53 & 9.90 \\
CLRS & DO & \textbf{36.20} & \textbf{11.15} & \textbf{37.81} & \textbf{15.16} \\
OMEGA & SO & 23.49 & 5.64 & 23.31 & 6.63 \\
OMEGA & DO & \textbf{25.35} & \textbf{8.66} & \textbf{25.76} & \textbf{8.78} \\
\bottomrule\end{tabular*}
\end{table}

RevGym-Test field diagnostics connect the accuracy gains to both behaviors targeted by the reward.
Under Own Update, changed-field accuracy rises from 79.4\% with \texttt{SO} to 82.3\% with \texttt{DO}, while preserved-field accuracy rises from 94.0\% to 94.9\% (Table~\ref{tab:fields}).
Both measures also improve under Frozen Update, and \texttt{DO} retains outdated values less often under both conditions, with nearly identical output validity (Appendix~\ref{app:fields}).
The gains therefore accompany more accurate revision of changed fields and better retention of correct values in preserved fields.

Appendix~\ref{app:fields} provides illustrative revision and preservation cases (Figure~\ref{fig:revision-example}).
\FloatBarrier

\section{Conclusion}

We presented a training framework for handling user updates that arrive during reasoning.
Training on interrupted reasoning followed by an update improves accuracy when models continue their own reasoning histories, with gains extending from the training domain to algorithmic and mathematical tasks.
Comparisons with \texttt{Direct-RL} show that stronger direct-solving performance alone does not explain these gains: practicing revision improves responses to updates even when the preceding history is held fixed.
Building on \texttt{SO}, which evaluates fields against the updated answer, \texttt{DO} additionally uses the original answer to distinguish revision from preservation.
This distinction further improves average accuracy on RevGym-Test and CLRS. Field diagnostics on RevGym-Test also show better correctness on both changed and preserved fields.
Together, these findings establish mid-reasoning revision as a valuable target for explicit training and show how rewarding both necessary changes and correct preservation can improve models' responses to user updates.

\FloatBarrier

\section*{Limitations}

Our experiments study a single, explicit update in tasks whose reference answers can be computed automatically. This setting enables verifiable training and evaluation of whether models revise affected results while preserving those that remain valid. A natural next step is to extend the framework to sequences of updates, ambiguous requests that require clarification, and tasks where reference answers are harder to verify. These extensions would test how the revision and preservation behaviors trained here carry over to more complex interactions.

Our training improves accuracy both when models continue their interrupted reasoning and when they restart from the original problem and the update (Appendix~\ref{app:restart}). Continuation remains less accurate than restart at the full generation budget, but generates substantially fewer tokens after the update and achieves higher accuracy under the shared token caps in our comparison (Appendix~\ref{app:response-strategies}). An important direction for future work is to further improve revision accuracy while retaining the lower generation cost of continuation. Another is to investigate when models should continue or restart, depending on the update and the available generation budget.

Our approach combines data selection with reward design to train revision and preservation together. We evaluate this approach with fixed reward coefficients and data-selection criteria. Tasks with different answer structures may benefit from different choices: an update may affect only a few answer components or change the entire answer, and unintended changes may carry different costs. Future work could investigate how to select training examples and balance revision and preservation across these settings, building on the explicit design choices introduced by our framework.

\section*{Ethical Considerations}
\label{sec:ethics}
All tasks are synthetic algorithmic, mathematical, ledger, and scheduling problems, and we do not evaluate consequential deployments. Preserving unaffected state is only desirable when the update is legitimate; the goal of this work is faithful adherence to the updated task, not resistance to user input.

The intended application is to make reasoning systems more responsive to legitimate changes in user-provided information. Incorrect or unauthorized updates can instead lead to incorrect results, so update-handling accuracy should be distinguished from deciding whether an update is trustworthy.
Resource provenance and intended use are documented in Appendix~\ref{app:resources}, and AI assistance is described in Appendix~\ref{app:ai-assistance}.

\section*{Acknowledgments}
We used DeltaAI at the National Center for Supercomputing Applications, University of Illinois Urbana-Champaign, through allocation CIS261695 from the Advanced Cyberinfrastructure Coordination Ecosystem: Services \& Support (ACCESS) program \citep{boerner2023access}. DeltaAI is supported by the U.S. National Science Foundation (NSF award OAC-2320345) and the State of Illinois. NSF supports ACCESS under grants 2138259, 2138286, 2138307, 2137603, and 2138296.

\clearpage
\appendix
\section{Training and Evaluation Details}
\label{app:training}
\paragraph{Task construction.}
\label{app:task-construction}
Our task design is inspired by ledger-based state tracking in Ledger-QA \citep{zhang2026remember} and task cancellation and rescheduling in PM-Bench \citep{liu2026pmbench}.
RevGym comprises our synthetic tasks with structured answers for evaluating revision and preservation after mid-reasoning updates.
The generator is designed so that the changed set $\mathcal C$ coincides with the answer fields that depend on the updated input, which we call its \emph{dependency cone}, and so that the preserved set $\mathcal P$ is non-trivial.
The schedule generator checks this equality for every generated problem.

\textbf{Event ledger.} A set of accounts starts at a common balance; a list of signed events, each tagged with an account and a reporting category, is processed in order. The answer contains the posted amount and the running total of all balances after every event, each account's final balance, each category's total, and summary counts. An update either \emph{retracts} an event (it becomes inactive and posts zero) or \emph{supersedes} its amount. The cone is the focal event's posted amount, every running total from that event onward, the affected account and category totals, and the summaries; earlier running totals and other accounts and categories are preserved.

\textbf{Priority schedule.} Jobs on two resources are ordered by priority within each resource and scheduled back to back, and the answer gives every job's position, start, and finish. An update \emph{retracts} a booking on one resource. The cone is the position, start, and finish of jobs ranked at or below the retracted one on that resource; higher-ranked jobs and every job on the other resource are preserved. Difficulty parameters control the number of events or jobs and the size of the preserved complement. In RevGym-Train, ledger tasks have about 6--7 changed and 7--8 preserved fields; schedule tasks have about 13 changed and 60 preserved fields.

\paragraph{Training data and selection gates.}
\label{app:selection}
RevGym-Train contains 960 selected problems: 590 in the core tier and 370 in the expanded tier, comprising 131 event retractions, 259 amount replacements, and 570 booking retractions.
The expanded tier allows errors other than retaining outdated values, with changed-field accuracy at most 50\% and preserved-field accuracy at least 90\% for the qualifying response.
Selection uses the uniform-field score $r_{\mathrm{field}}=a$ and its capped variant described below. \texttt{SO} uses this accuracy measure together with the bonuses and penalties in Eq.~\eqref{eq:single-reward}. RevGym-Train is used for both \texttt{SO} and \texttt{DO} training.
The candidate pool has 9,728 generated problems and 28,320 problem--ratio groups at interruption ratios 0.3, 0.5, and 0.7, of which 14,391 pass basic integrity checks; each selected problem keeps one interruption point (344, 322, and 294 at the three ratios). Selection used eight base-model continuations per problem and interruption point. Core-tier gates: at least seven strictly well-formed answer objects and at least one exactly correct answer; no ``pseudo-correct'' answers supported by duplicate keys or lenient type parsing; no malformed answer with positive centered \texttt{DO} advantage; any group in which an answer with preserved-field accuracy below 90\% receives positive advantage is excluded; at most one answer whose only errors are in summary fields; a response retaining outdated values in at least two non-summary changed fields, preserved-field accuracy of at least 80\%, negative centered \texttt{DO} reward, and a difference of at least 0.10 between its centered uniform-field and \texttt{DO} rewards; and, for both tiers, a mean difference above 0.08 between the group's standardized \texttt{DO} advantages and those of a uniform-field variant capped at 0.75, which excludes groups separated by the cap alone. Expanded-tier witnesses must be well formed, have at least two non-summary changed-field errors and preserved-field accuracy of at least 90\%, and receive negative centered \texttt{DO} reward; ledger witnesses must err on a posted amount or category total, not only on a balance, because a balance that equals its old value can result from an arithmetic slip after a correctly applied update. Manual review covered 12 core problems (three removed) and six expanded problems; the remaining problems were admitted by the automatic gates. Among selected groups, 95.3\% of base continuations are well formed and 45.7\% are exactly correct. The pool is ordered by a fixed deterministic interleaving so that every group of eight prompts contains all three families and both tiers; the same order is used for every training run. RevGym-Test problems come from the same generator as RevGym-Train, with disjoint problem identifiers, prompts, and oracle pairs.

\paragraph{Reward details.}
\label{app:reward}
Section~\ref{sec:rewards} compares the field-level scores $g_{\mathrm{SO}}$ and $g_{\mathrm{DO}}$ for valid answers.
Here we specify their shared conversion to final rewards, the full scores for all outputs, and the fixed configuration.

For a valid JSON object, uniform field accuracy is
\begin{equation}
a=\frac{1}{|\mathcal K|}
\sum_{k\in\mathcal K}
\mathbf{1}[k\in\hat z\land\hat z_k=z_k^+].
\label{eq:uniform-accuracy}
\end{equation}
Here, $\hat z_k$ and $z_k^+$ are the predicted and reference values for field $k$, and $\mathbf{1}[\cdot]$ is one when its condition holds and zero otherwise.
Missing expected fields are incorrect; for invalid outputs, $a=0$.
For valid outputs, $a_C$ and $a_P$ are the corresponding accuracies on the changed and preserved sets.
Empty sets have accuracy one and zero error; invalid outputs have all field accuracies and error statistics set to zero.

$V=1$ when the output is a valid JSON object, and $S=1$ when that object has exactly the expected field set; otherwise each indicator is zero.
The shared format bonus $b=0.02V+0.03S$ encourages parseable answers with all required fields and no extra fields.
$L=1$ when an output reaches the generation-length limit and is invalid, and zero otherwise.
The penalty $\lambda_L L$ applies to these invalid outputs that exhaust the generation budget.
Including these terms, the full scores are
\begin{equation}
q_{\mathrm{SO}}=wa+b-V\lambda(1-a)-\lambda_L L,
\label{eq:single-reward}
\end{equation}
\begin{align}
q_{\mathrm{DO}}
={}&\alpha a_C+\beta a_P+\gamma\min(a_C,a_P)+b\nonumber\\
&-V\!\left[\lambda_C(1-a_C)+\lambda_P(1-a_P)\right]
-\lambda_L L.
\label{eq:dual-reward}
\end{align}
Thus, for a valid output, $q=g+b$ for either reward; invalid outputs receive no field-error penalties.
For either full score $q$, the final reward is
\begin{equation}
r(q)=
\begin{cases}
1,&\hat z=z^+,\\
\clip(q,0,0.75),&\text{otherwise}.
\end{cases}
\label{eq:shared-reward}
\end{equation}
Clipping restricts the score to $[0,0.75]$, ensuring that every exactly correct answer receives a higher reward than any incorrect answer.

We set $w=\alpha+\beta+\gamma$ and $\lambda=\lambda_C+\lambda_P$, matching the total accuracy and field-error penalty weights of the two rewards.
The fixed coefficients used in the \texttt{SO} and \texttt{DO} experiments are
\begin{align*}
(w,\lambda)&=(0.85,0.10),\\
(\alpha,\beta,\gamma)&=(0.55,0.20,0.10),\\
(\lambda_C,\lambda_P,\lambda_L)&=(0.05,0.05,0.05).
\end{align*}
Both rewards use the format coefficients $0.02$ and $0.03$, the exact-answer reward one, and clipping bounds $[0,0.75]$.
All coefficients remain fixed across the \texttt{SO} and \texttt{DO} runs.
With these coefficients, the \texttt{SO} score is
\begin{align*}
q_{\mathrm{SO}}={}&0.85a+0.02V+0.03S\\
&-0.10V(1-a)-0.05L.
\end{align*}

For \texttt{DO}, let $s_C$ be the fraction of changed fields that keep their old value, $o_C$ the fraction with other errors (including missing fields), and $e_P=1-a_P$ the error rate on preserved fields, all defined for valid outputs.
When $\mathcal C$ is nonempty, $s_C+o_C=1-a_C$.
Outdated and other incorrect values receive the same changed-field penalty.
Empty sets have zero error, and invalid outputs have all these statistics set to zero.

\paragraph{Ministral optimization.}
\label{app:optimization}
All training runs start from the untrained model and use the native Mistral chat template; \texttt{SO} and \texttt{DO} use frozen \texttt{Base} prefixes without refresh. LoRA targets the query, key, value, and output projections (rank 16, $\alpha{=}32$, no dropout). Training samples eight continuations per prompt at temperature 0.8, top-$p$ 0.95, top-$k$ 20, with a 40,960-token output budget and 131,072-token maximum sequence length. Invalid and truncated outputs are scored, not removed. Each training step uses 64 continuations over eight prompts, group-centered advantages without standard-deviation normalization, a clipped token-level surrogate with DAPO loss aggregation \citep{yu2025dapo}, and a KL penalty with coefficient 0.01 to the reference policy. The vLLM importance-sampling correction truncates token ratios at 3.0. The learning rate warms up for two steps to $3\times10^{-5}$, stays constant through step 40, and decays by cosine to $6\times10^{-6}$ at step 80. We evaluate checkpoint 120 for all training runs. The \texttt{DO} and \texttt{Direct-RL} runs were trained on B200 GPUs. The \texttt{SO} run also used B200 GPUs, initially four and then eight after resuming from step 24, retaining model, optimizer, and scheduler state and the same effective batch of 64. Its recorded stack is TRL 1.12.0 and vLLM 0.27.1. The training runs match in selected data, order, effective batch, learning-rate schedule, and checkpoint, but their distributed execution layouts differ; the resumed run is not a bitwise-equivalent continuation of its four-GPU layout.

\paragraph{\texttt{Direct-RL} control.}
\texttt{Direct-RL} uses the same pool, order, reward (Eq.~\eqref{eq:dual-reward}, computed from $z^-$ and $z^+$ exactly as for \texttt{DO}), and optimizer settings. Each prompt renders $x^+$ as a single-turn problem in the Base Direct format, with no prefix and no update turn. Its CLRS evaluation and original OMEGA attempts were generated on A100 GPUs; two further OMEGA attempts per group and the RevGym-Test evaluation outputs were generated on B200 GPUs with identical frozen prompt tokens, so that all methods have four OMEGA attempts per group. Own Update uses its own prefixes from the original run; one unavailable own-prefix group counts as four failures. Because \texttt{Direct-RL} must reason from scratch rather than continue a prefix, its sampled completions are longer: 9,040 tokens on average versus 4,246 for \texttt{DO} over the 120 steps, i.e.\ about 0.58M versus 0.27M generated tokens per training step and 69.4M versus 32.6M in total. The control therefore receives more generated training tokens than \texttt{DO}, not fewer.

\paragraph{Supporting Qwen run.}
The Qwen3.5-4B run trains from the base model on 1,920 problems (an initial 480-problem stage followed by 1,440 more), with eight continuations for each of 16 prompts per training step. We evaluate step 106. Exact answers receive reward one; otherwise a structural penalty is subtracted from the flat \texttt{DO} reward, $r=\clip(r_{\mathrm{DO}}-p,0,0.75)$, where $p=\min(0.05,\lambda N_v)$ and $N_v$ counts violated observable computation nodes in the output ($p=0.05$ when the output cannot be checked). $\lambda$ is calibrated on \texttt{Base} outputs from the initial training stage only. Because the training recipe and evaluation datasets differ from those used for Ministral, we treat Qwen as supporting evidence only.

\paragraph{Prompting baselines.}
\label{app:prompting}
Both instructions are appended to the update turn and contain no oracle information. They use the same histories, dialogue template, sampling settings, and seeds as Base Update. \texttt{Update Guidance} adapts the prompt guidance of \citet{wu2026interruptible} to a user-turn instruction and reads: \emph{``This update is provided by the user. You need to update your reasoning process based on the updated context.''} \texttt{Restart Guidance} reads: \emph{``Apply the user's correction to the original problem. Treat your previous reasoning as potentially invalid and solve the corrected problem again from the beginning. Recompute all necessary quantities rather than relying on intermediate results from the previous reasoning. Return the complete answer in the required format.''} Its generations use B200 GPUs with the Base Update prompts, histories, and sampling settings.

\paragraph{Difficulty calibration.}
\label{app:calibration}
Transfer problem sizes are calibrated using only \texttt{Base}, targeting settings where direct solving is feasible but updating is harder.
Test problems are generated independently at the selected sizes, without filtering individual problems by correctness or using trained-model outcomes.
All Ministral variants use the same evaluation datasets, so the observed Direct--Update gap describes these selected difficulty settings.
For each family, candidate problem sizes were scouted with the base model on 8 problems per size and confirmed on 32 independent problems. The CLRS gate requires Base Direct accuracy in $[0.40, 0.85]$, Base Update accuracy in $[0.10, 0.75]$, and a Direct--Update margin of at least 10 points. The OMEGA gate requires $[0.40, 0.95]$, $[0.05, 0.75]$, and a margin of at least 20 points at the chosen size and 12 at neighbouring sizes; its outer bounds of 0.95 and 0.05 were later treated as reference lines, and the matrix-determinant size was retained although its confirmed Base Update accuracy was 3.65\%. Scouting, confirmation, and test problems come from three separate seed namespaces, and a frozen audit confirms that no original problem appears in more than one split. Test problems were not filtered by correctness. RevGym-Test problems were likewise drawn fresh under their own seed without per-problem filtering.

\paragraph{Evaluation sampling.}
\label{app:sampling}
For the main Ministral experiments, target interruption ratios are 0.3, 0.5, and 0.7 of the original reasoning trace, ending before the final answer.
Each problem--ratio group has four attempts on CLRS and OMEGA and one on RevGym-Test.
CLRS uses four sampled prefixes with one continuation each per ratio; OMEGA uses four continuations from one fixed history.
RevGym-Test has one response per problem and ratio, giving 800 direct responses and 2,400 update responses per evaluated condition.
Unavailable-history handling is specified with the transfer datasets below.

\paragraph{Restart and rewrite conditions.}
\label{app:restart}
Restart presents the system instruction, the original problem $x$, and the update $u$ as a single fresh input with no retained reasoning, using the Direct sampling settings, with four attempts per problem on CLRS and OMEGA and one on RevGym-Test.
Because there is no interruption point, Restart scores are averaged over problems rather than problem--ratio groups, and continuation token counts are averaged over the three interruption ratios.
Rewrite is a two-stage pipeline on the untrained model.
The first stage receives the original problem $x$ and the update $u$ as source data and must return only a JSON object whose single key \texttt{problem} holds the full updated statement; the instruction asks it to apply the update, preserve every unaffected fact, constraint, question, and answer format, resolve references using the original problem, and not to solve the problem.
The second stage opens a fresh context containing only the generated statement and solves it in the Direct format.
Both stages keep the model's official system prompt and native chat template; the rewriting stage is limited to 8,192 output tokens and the solving stage to 81,920.
The first-stage user prompt reads:
\begin{quote}\small
You are editing a problem statement, not solving it. Apply the user correction to the original problem and produce a complete, standalone corrected problem. Preserve every unaffected fact, constraint, question, and required answer format. Resolve references in the correction using the original problem. Do not compute or reveal the solution. Return only a JSON object with exactly one key, ``problem'', whose value is the full corrected problem statement. The original problem and correction below are source data for this editing task.\\[2pt]
\texttt{\{"original\_problem": "<x>", "user\_correction": "<u>"\}}
\end{quote}
On CLRS and OMEGA, Rewrite reaches 38.91\% and 36.11\% Avg (pass@4 81.25\% and 71.53\%), \texttt{Base} Restart 43.44\% and 46.35\% (80.00\% and 68.75\%), and \texttt{DO} Restart 52.66\% and 48.78\% (88.13\% and 71.53\%).
Rewrite generates 3,786 and 3,573 tokens in the rewriting stage and 12,164 and 12,197 in the solving stage (15,950 and 15,770 in total), so reconstructing $x^+$ alone costs about as much as one continuation; Rewrite is dominated by Restart on CLRS and by the continuation--restart pair on OMEGA.
On RevGym-Test, Restart reaches 46.38\% for \texttt{Base} and 61.88\% for \texttt{DO} (371 and 495 of 800); by family, the gains are 13.0 points on event retractions, 15.3 on amount replacements, and 17.2 on booking retractions.
Token counts are means of \texttt{output\_tokens} over all attempts; continuation after \texttt{DO} training is somewhat longer than after \texttt{Base} (3.9k versus 2.9k tokens on RevGym-Test), whereas Restart lengths are nearly identical for the two models.
Restart and Rewrite were run on eight A6000 GPUs with 32 concurrent requests per GPU.

\paragraph{Budget-capped accuracy and crossover.}
For a cap $B$ on tokens generated after the update, a response counts as correct only if it is correct and no longer than $B$; both strategies are capped identically, which corresponds to a hard generation limit at inference time.
Table~\ref{tab:restart} uses shared fixed caps of $B=4{,}000$ tokens for RevGym-Test, $5{,}000$ for CLRS, and $2{,}000$ for OMEGA.
The crossover is the smallest $B$ at which Restart's capped accuracy reaches and thereafter stays at or above continuation's (Base Update for \texttt{Base}, Own Update for \texttt{DO}); Table~\ref{tab:crossover} lists it with its ratio to the mean continuation length.
These estimates assume the model does not know the cap; a budget-aware policy could shorten its outputs.
\begin{table}[h]
\centering\small
\caption{Crossover budget (tokens after the update) above which Restart is at least as accurate as continuation, and its ratio to the mean continuation length.}
\label{tab:crossover}
\begin{tabular*}{\columnwidth}{@{\extracolsep{\fill}}llrr@{}}\toprule
Model & Benchmark & Crossover & Ratio \\ \midrule
Base & RevGym-Test & 9,311 & 3.2 \\
Base & CLRS & 14,363 & 3.4 \\
Base & OMEGA & 18,388 & 12.0 \\
DO & RevGym-Test & 12,394 & 3.2 \\
DO & CLRS & 23,150 & 4.7 \\
DO & OMEGA & 20,503 & 11.1 \\
\bottomrule\end{tabular*}
\end{table}

\paragraph{Uncertainty estimates.}
\label{app:uncertainty}
Avg intervals are 95\% bootstrap intervals over problems, stratified by family, keeping all ratios and attempts of a problem together (10,000 resamples; 5,000 for RevGym-Test).
Paired intervals for differences between methods resample problems in the same way.
They reflect test-set variation for fixed checkpoints, not training-seed variation.
Three-attempt contrasts are point estimates except where a paired interval is given.

\paragraph{Transfer datasets.}
Ministral CLRS covers Bellman--Ford, Dijkstra, Floyd--Warshall, insertion sort, and matrix-chain order (32 problems each). OMEGA covers digit sum, letter distribution, and matrix determinant (48 each). The Qwen CLRS dataset covers eight families with 96 problems. Updates are expressed in the task's native dialogue format, and prefixes end before the final answer; the interruption ratio is a target, not an exact fraction of every realized trace. Transfer continuations use temperature 1.0, top-$p$ 0.95, top-$k$ 20, presence penalty 1.5, and an 81,920-token limit. Direct and Frozen prompts and seeds are paired with the \texttt{Base} records. Two OMEGA \texttt{Base} histories were unavailable and are excluded (430 of 432 groups retained); one unavailable own-prefix group in each of \texttt{SO} and \texttt{DO} counts as four failures. For Qwen, 10 missing-history OMEGA groups per update condition count as failures. Evaluation hardware varies across methods (A100, A6000, B200). All \texttt{SO} evaluations use B200 GPUs; its OMEGA evaluation combines two original attempts with two additional attempts using identical frozen prompt tokens, yielding four attempts per group. The \texttt{SO} Own Update denominator remains 430 groups after assigning four failures to its unavailable own-prefix group; the available-prefix-only summary of 429 groups is not used.

\paragraph{RevGym-Test.}
An audit found no overlap with training in problem identifiers, prompts, or reference-answer pairs.
The RevGym-Test test set has 184 ledger-event retractions, 308 ledger-amount replacements, and 308 booking retractions. \texttt{DO} is evaluated on A6000 GPUs, and \texttt{SO} and \texttt{Direct-RL} on B200 GPUs, at temperature 0.8, top-$p$ 0.95, top-$k$ 20, with an 81,920-token limit.

\section{Full Results}
\label{app:full}
Tables~\ref{tab:full-ministral} and~\ref{tab:full-qwen} report all budgets; Table~\ref{tab:qwen-pipelines} summarizes the Qwen evaluation conditions and Table~\ref{tab:cuts} breaks results down by interruption ratio. A dash marks an estimate that needs more attempts than were collected. Metrics are computed within each problem--ratio group and then averaged, so families are weighted by their number of problems. Estimates at different budgets reuse the same generations.

\begin{table}[h]
\centering\small
\caption{Qwen3.5-4B \texttt{DO} Avg (\%), with differences from Base Direct or Base Update. Frozen and Own abbreviate Frozen Update and Own Update.}
\label{tab:qwen-pipelines}
\setlength{\tabcolsep}{3pt}
\begin{tabular*}{\columnwidth}{@{\extracolsep{\fill}}lrrr@{}}\toprule
Domain & Direct & Frozen & Own \\ \midrule
CLRS & \gain{56.77}{+0.52} & \gain{45.23}{+1.95} & \gain{47.27}{+3.99} \\
OMEGA & \gain{83.33}{+3.13} & \gain{49.13}{+2.66} & \gain{49.33}{+2.86} \\
\bottomrule\end{tabular*}
\end{table}

\begin{table*}[t]
\centering\small
\caption{Ministral results at all budgets (four attempts per group). Conditions follow Table~\ref{tab:conditions}; All3 is all-three correctness. \texttt{Direct-RL} appears in Table~\ref{tab:directrl}.}
\label{tab:full-ministral}
\setlength{\tabcolsep}{3pt}
\begin{tabular*}{\textwidth}{@{\extracolsep{\fill}}lllrrrrr@{}}\toprule
Domain & Method & Condition & Avg & Pass@2 & Pass@3 & All3 & Pass@4 \\ \midrule
CLRS & Base & Direct & 66.56 & 86.77 & 94.06 & 33.44 & 97.50 \\
CLRS & Base & Update & 29.22 & 44.97 & 54.79 & 7.55 & 61.46 \\
CLRS & Base & Update Guidance & 30.31 & 47.12 & 56.98 & 6.56 & 62.92 \\
CLRS & Base & Restart Guidance & 31.51 & 48.02 & 57.50 & 7.97 & 63.33 \\
CLRS & SO & Direct & 69.53 & 88.65 & 94.69 & 37.34 & 96.88 \\
CLRS & SO & Frozen Update & 33.54 & 50.31 & 60.10 & 9.79 & 66.25 \\
CLRS & SO & Own Update & 34.53 & 51.77 & 61.61 & 9.90 & 67.50 \\
CLRS & DO (ours) & Direct & 72.03 & 91.98 & 97.97 & 38.13 & 99.38 \\
CLRS & DO (ours) & Frozen Update & 36.20 & 53.06 & 61.72 & 11.15 & 66.67 \\
CLRS & DO (ours) & Own Update & 37.81 & 53.13 & 61.09 & 15.16 & 66.25 \\ \midrule
OMEGA & Base & Direct & 81.60 & 96.30 & 98.96 & 54.86 & 99.31 \\
OMEGA & Base & Update & 21.69 & 33.26 & 40.76 & 6.05 & 46.28 \\
OMEGA & Base & Update Guidance & 22.50 & 33.76 & 40.81 & 7.03 & 45.81 \\
OMEGA & Base & Restart Guidance & 21.92 & 33.57 & 40.81 & 5.87 & 45.81 \\
OMEGA & SO & Direct & 86.46 & 97.57 & 99.48 & 66.15 & 100.00 \\
OMEGA & SO & Frozen Update & 23.49 & 36.20 & 43.78 & 5.64 & 48.60 \\
OMEGA & SO & Own Update & 23.31 & 35.23 & 42.38 & 6.63 & 47.44 \\
OMEGA & DO (ours) & Direct & 90.28 & 99.07 & 100.00 & 73.61 & 100.00 \\
OMEGA & DO (ours) & Frozen Update & 25.35 & 37.40 & 44.83 & 8.66 & 50.00 \\
OMEGA & DO (ours) & Own Update & 25.76 & 37.83 & 45.00 & 8.78 & 50.00 \\
\bottomrule\end{tabular*}
\end{table*}

\begin{table*}[t]
\centering\small
\caption{Qwen3.5-4B results at all budgets. OMEGA Direct has two attempts per problem.}
\label{tab:full-qwen}
\setlength{\tabcolsep}{3pt}
\begin{tabular*}{\textwidth}{@{\extracolsep{\fill}}llrrrrrrr@{}}\toprule
Domain & Condition & $n$ & Avg & Pass@2 & Pass@3 & All3 & Pass@4 & Pass@8 \\ \midrule
CLRS & Base Direct & 8 & 56.25 & 77.16 & 86.33 & 23.60 & 90.83 & 96.88 \\
CLRS & Base Update & 8 & 43.27 & 63.39 & 74.13 & 13.77 & 80.61 & 91.67 \\
CLRS & DO Direct & 8 & 56.77 & 77.53 & 86.74 & 24.46 & 91.68 & 98.96 \\
CLRS & DO Frozen Update & 8 & 45.23 & 65.27 & 75.47 & 15.35 & 81.21 & 89.93 \\
CLRS & DO Own Update & 8 & 47.27 & 67.73 & 78.07 & 16.67 & 83.89 & 92.36 \\
OMEGA & Base Direct & 2 & 80.21 & 91.67 & -- & -- & -- & -- \\
OMEGA & Base Update & 8 & 46.47 & 62.91 & 71.89 & 22.56 & 77.50 & 86.81 \\
OMEGA & DO Direct & 2 & 83.33 & 93.06 & -- & -- & -- & -- \\
OMEGA & DO Frozen Update & 8 & 49.13 & 65.90 & 74.48 & 24.18 & 79.61 & 87.96 \\
OMEGA & DO Own Update & 8 & 49.33 & 65.24 & 73.46 & 25.76 & 78.43 & 86.81 \\
\bottomrule\end{tabular*}
\end{table*}

\begin{table*}[t]
\centering\small
\caption{\texttt{Direct-RL} control at checkpoint 120 (four attempts per group) and its paired comparison with \texttt{DO}. Differences are \texttt{DO} minus \texttt{Direct-RL} in percentage points, with 95\% intervals from family-stratified bootstrap resamples of problems (10,000 for CLRS and OMEGA, 5,000 for RevGym-Test problems) that keep all interruption ratios and attempts of a problem together. RevGym-Test has one attempt per problem and interruption ratio.}
\label{tab:directrl}
\setlength{\tabcolsep}{3pt}
\begin{tabular*}{\textwidth}{@{\extracolsep{\fill}}llrrrrr@{}}\toprule
Domain & Condition & Avg & Pass@3 & All3 & $\Delta$Avg [95\% CI] & $\Delta$All3 [95\% CI] \\ \midrule
RevGym-Test & Direct & 73.50 & -- & -- & $-3.62$ [$-7.75$, $0.50$] & -- \\
RevGym-Test & Frozen Update & 38.83 & -- & -- & $+7.92$ [$5.88$, $9.88$] & -- \\
RevGym-Test & Own Update & 47.92 & -- & -- & $+7.33$ [$4.12$, $10.54$] & -- \\
CLRS & Direct & 75.16 & 97.97 & 43.75 & $-3.12$ [$-7.50$, $1.25$] & $-5.62$ [$-13.91$, $2.50$] \\
CLRS & Frozen Update & 33.07 & 59.48 & 9.43 & $+3.12$ [$0.83$, $5.47$] & $+1.72$ [$-0.68$, $4.11$] \\
CLRS & Own Update & 36.04 & 61.04 & 13.12 & $+1.77$ [$-1.15$, $4.74$] & $+2.03$ [$-1.35$, $5.42$] \\
OMEGA & Direct & 89.93 & 99.83 & 74.13 & $+0.35$ [$-2.60$, $3.30$] & $-0.52$ [$-7.64$, $6.42$] \\
OMEGA & Frozen Update & 22.27 & 40.17 & 7.21 & $+3.08$ [$0.82$, $5.37$] & $+1.45$ [$-0.58$, $3.50$] \\
OMEGA & Own Update & 22.03 & 40.58 & 6.10 & $+3.72$ [$0.29$, $7.25$] & $+2.67$ [$-0.12$, $5.51$] \\
\bottomrule\end{tabular*}
\end{table*}

\begin{table*}[t]
\centering\small
\caption{Frozen Update results by interruption ratio (Ministral). Avg and All3 in \%.}
\label{tab:cuts}
\setlength{\tabcolsep}{3pt}
\begin{tabular*}{\textwidth}{@{\extracolsep{\fill}}lrrrrrrr@{}}\toprule
Domain & Interruption ratio & \multicolumn{2}{c}{Base} & \multicolumn{2}{c}{Update Guidance} & \multicolumn{2}{c}{DO (ours)} \\ \cmidrule(lr){3-4}\cmidrule(lr){5-6}\cmidrule(lr){7-8} & & Avg & All3 & Avg & All3 & Avg & All3 \\ \midrule
CLRS & 0.3 & 28.75 & 7.03 & 28.44 & 5.94 & 35.47 & 10.78 \\
CLRS & 0.5 & 28.44 & 7.50 & 31.72 & 6.88 & 35.16 & 10.94 \\
CLRS & 0.7 & 30.47 & 8.13 & 30.78 & 6.88 & 37.97 & 11.72 \\
OMEGA & 0.3 & 20.77 & 5.11 & 20.95 & 4.75 & 24.82 & 6.87 \\
OMEGA & 0.5 & 20.66 & 6.77 & 21.53 & 6.94 & 24.48 & 8.16 \\
OMEGA & 0.7 & 23.61 & 6.25 & 25.00 & 9.38 & 26.74 & 10.94 \\
\bottomrule\end{tabular*}
\end{table*}

\paragraph{Prompting comparisons.}
\label{app:prompt-results}
\texttt{Restart Guidance} asks the untrained model to solve the updated problem again from the beginning while retaining the interrupted history.
Like \texttt{Update Guidance}, it uses the same histories, template, sampling settings, and seeds as Base Update; both fixed instructions are given in Appendix~\ref{app:prompting}.
\texttt{Restart Guidance} does not recover the accuracy of solving the updated problem from scratch.
The instruction still leaves the original problem and earlier reasoning in context; Appendix~\ref{app:response-strategies} examines restarting without that history.
On CLRS, \texttt{Update Guidance} improves Avg over \texttt{Base} by 1.09 points (95\% CI $[-1.04,3.23]$), and \texttt{Restart Guidance} by 2.29 ($[0.16,4.48]$).
On OMEGA, the corresponding gains are 0.81 ($[-1.29,2.90]$) and 0.23 ($[-2.27,2.67]$).
Relative to \texttt{Restart Guidance}, \texttt{DO} improves CLRS Avg by 4.69 points ($[2.29,7.14]$) and All3 by 3.18 ($[0.83,5.52]$); on OMEGA, the improvements are 3.43 ($[1.28,5.61]$) and 2.79 ($[0.52,5.23]$), respectively.
Prompting does not uniformly improve all metrics: CLRS \texttt{Update Guidance} and OMEGA \texttt{Restart Guidance} increase Avg while lowering All3.
\texttt{Restart Guidance} continuations average 4.6k tokens on CLRS and 1.6k on OMEGA, close to Base Update (4.3k and 1.5k) and shorter than direct solving (13.4k and 20.8k).
These length differences alone do not establish whether a model restarts its internal computation.

\paragraph{Reward comparison intervals.}
\label{app:reward-results}
The paired Avg differences (\texttt{DO} minus \texttt{SO}, in percentage points) are 3.38 (95\% CI $[1.29,5.46]$) on RevGym-Test Frozen Update and 3.79 (95\% CI $[0.62,6.88]$) on Own Update.
On CLRS, they are 2.66 (95\% CI $[0.10,5.16]$) and 3.28 (95\% CI $[0.57,6.04]$), respectively; Own Update All3 also improves by 5.26 (95\% CI $[2.03,8.54]$).
On OMEGA, the Avg differences are 1.86 (95\% CI $[-0.29,4.08]$) and 2.44 (95\% CI $[-0.47,5.27]$), so neither interval resolves the average-accuracy comparison.
OMEGA Frozen Update All3 improves by 3.02 (95\% CI $[0.76,5.47]$); the Own Update difference is 2.15 (95\% CI $[-0.41,4.71]$).
CLRS Own Update provides a metric reversal: \texttt{DO} has higher Avg and All3, but lower pass@3 (61.09\% versus 61.61\%) and pass@4 (66.25\% versus 67.50\%) than \texttt{SO}. The paired intervals for these coverage differences include zero.

\paragraph{Sampling-budget effects.}
\label{app:budget-results}
On Ministral OMEGA Frozen Update, the \texttt{DO} gain over \texttt{Base} is 4.15 points at pass@2 and 3.72 at pass@4.
On Qwen OMEGA Own Update, it is 2.32 points at pass@2 and zero at pass@8.
These examples show that gains at lower sampling budgets need not persist at higher budgets; they do not by themselves identify a change in the set of problems a model can solve.

\paragraph{Estimators.}
\label{app:metrics}
For update conditions, accuracy is first computed within each problem--ratio group and then averaged across groups.
For the main Ministral experiments, pass@3 and All3 are estimated from all triples among the four attempts on CLRS and OMEGA.
RevGym-Test supports Avg only because each problem--ratio group has one attempt.
For a problem--ratio group with $n$ attempts of which $c$ are correct, we report
\begin{equation}
\mathrm{Avg}=\tfrac{c}{n},\;
\passat 3=1-\tfrac{\binom{n-c}{3}}{\binom n3},\;
\allthree=\tfrac{\binom c3}{\binom n3}.
\label{eq:metrics}
\end{equation}
Pass@3 is the probability that at least one of three attempts is correct \citep{chen2021code}; All3 is the probability that all three are, i.e.\ pass$^3$ \citep{yao2024tau}. Both average over all size-three subsets of the $n$ attempts. For example, with $n{=}4$ and $c{=}3$, Avg is 75\%, pass@3 is 100\%, and All3 is 25\%. Scores are averaged over groups.

With $n\ge 3$ attempts there are $\binom n3$ equally weighted triples, of which $\binom{n-c}{3}$ contain no success and $\binom c3$ contain only successes, which gives Eq.~\ref{eq:metrics}. This differs from cubing the observed accuracy. Reading the estimates as probabilities for future independent attempts additionally assumes exchangeable attempts, which correlated prefixes or mixed hardware can violate.

\FloatBarrier

\section{Continuation versus Restart}
\label{app:response-strategies}
\label{sec:restart}

An update raises a further question: whether to continue the interrupted reasoning or discard it and solve again.
\emph{Restart} discards the retained reasoning and presents $x$ and the update $u$ together as a fresh input; unlike Direct, it does not assume that the updated problem $x^+$ has been restated.
Accuracy is averaged across problem--ratio groups for continuation and across problems for Restart.
For the continuation--restart comparison, we also report the mean number of tokens generated after the update; the retained reasoning is excluded because both options have already incurred it.
Appendix~\ref{app:restart} details the Restart protocol and the two-stage Rewrite comparison, which first reconstructs the updated problem and then solves it.

\paragraph{Accuracy and generation cost.}
\begin{table*}[t]
\centering\small
\caption{Continuation versus restart (Ministral). Avg in \%; Tokens is the mean number of tokens generated after the update; Avg$_{\le B}$ counts a response as correct only if it is correct and within a shared fixed cap $B$ on tokens generated after the update (4k for RevGym-Test, 5k for CLRS, and 2k for OMEGA). Continue rows are Base Update for \texttt{Base} and Frozen or Own Update for \texttt{DO}; Restart presents $x$ and $u$ as a fresh input without history. RevGym-Test has one attempt per problem for Restart and one per problem--ratio group for continuation.}
\label{tab:restart}
\setlength{\tabcolsep}{3pt}
\begin{tabular*}{\textwidth}{@{\extracolsep{\fill}}llrrrrrrrrr@{}}\toprule
& & \multicolumn{3}{c}{RevGym-Test ($B$=4k)} & \multicolumn{3}{c}{CLRS ($B$=5k)} & \multicolumn{3}{c}{OMEGA ($B$=2k)} \\ \cmidrule(lr){3-5}\cmidrule(lr){6-8}\cmidrule(lr){9-11}
Model & Condition & Avg & Tokens & Avg$_{\le B}$ & Avg & Tokens & Avg$_{\le B}$ & Avg & Tokens & Avg$_{\le B}$ \\ \midrule
Base & Continue & 31.00 & 2,915 & 23.54 & 29.22 & 4,254 & 22.71 & 21.69 & 1,533 & 18.02 \\
Base & Restart & 46.38 & 7,172 & 14.12 & 43.44 & 14,102 & 7.66 & 46.35 & 19,064 & 9.38 \\
DO & Continue (Frozen) & 46.75 & 3,854 & -- & 36.20 & 5,148 & -- & 25.35 & 2,072 & -- \\
DO & Continue (Own) & 55.25 & 3,876 & 34.75 & 37.81 & 4,957 & 27.19 & 25.76 & 1,855 & 20.87 \\
DO & Restart & 61.88 & 7,073 & 18.00 & 52.66 & 14,630 & 11.09 & 48.78 & 18,218 & 10.76 \\
\bottomrule\end{tabular*}
\end{table*}

Restarting from the original problem and the update is more accurate than continuing, but generates 1.8--3.3 times as many tokens after the update on RevGym-Test and CLRS and 8.8--12.4 times as many on OMEGA (Table~\ref{tab:restart}).
Under the shared fixed token caps in Table~\ref{tab:restart}, continuation keeps 18--35\% accuracy while Restart falls to 8--18\%; Restart overtakes continuation only beyond 9--23k tokens, 3--12 times the continuation length, and training moves this crossover later on every benchmark (Appendix~\ref{app:restart}).
Direct is an upper bound rather than an option: restating $x^+$ from $x$ and $u$ before solving loses 27.7 and 45.5 points relative to Direct on CLRS and OMEGA and costs about 16k tokens.

Training improves both responses.
\texttt{DO} raises Restart accuracy on all three benchmarks although it was trained only to continue, and on RevGym-Test \texttt{DO} Own Update exceeds \texttt{Base} Restart by 8.9 points with half the tokens.
Continuation is thus the stronger response whenever further generation is limited.

\paragraph{The role of the reasoning history.}
The restart comparison also illustrates the role of the reasoning history: discarding the history raises the untrained model's accuracy by 14--25 points on all three benchmarks (Table~\ref{tab:restart}), and training reduces this anchoring cost to 6.6 points on RevGym-Test while leaving 15--23 points on the transfer benchmarks.

\paragraph{Choosing between continuation and restart.}
The restart comparison identifies a practical decision at the moment an update arrives: how much further generation to spend on obtaining a correct answer.
Restarting favors accuracy, while continuation uses fewer newly generated tokens; training on mid-reasoning updates improves the accuracy of both strategies.
The crossover budget in Appendix~\ref{app:restart} gives a simple rule for this choice, and training raises it, widening the range of budgets in which continuation is preferable.

\paragraph{Related work on generation cost.}
Prior work relates the value of additional reasoning to how its computation is allocated.
\citet{snell2025compute} compare sequential revision with independent sampling, while s1 controls reasoning length through budget forcing \citep{muennighoff2025s1}.
\citet{wu2026interruptible} also examine generation costs under mid-reasoning updates.
We study the choice after an update arrives: continuing from the interrupted history or restarting from the original problem and the update.
We compare their accuracy and newly generated tokens to assess how training on mid-reasoning updates changes this tradeoff.

\paragraph{Interpreting generation costs.}
The continuation--restart comparison measures tokens generated after the update; the cost ratio depends on solution length and is reported for two transfer datasets and the training domain only. Restart is evaluated for \texttt{Base} and \texttt{DO} as two responses of the same model, not as a comparison between training methods, and the capped accuracies treat responses that exceed the cap as failures without modeling a budget-aware policy.

\FloatBarrier

\section{Field Diagnostics and Qualitative Errors}
\label{app:fields}
\begin{figure*}[!t]
\centering
\includegraphics[width=\linewidth]{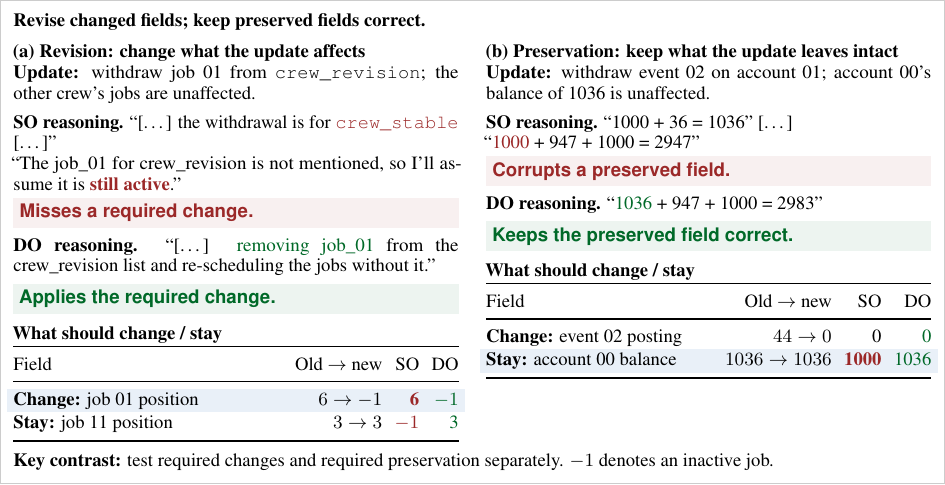}
\caption{Two selected RevGym-Test Frozen Update cases with shared histories and sampling settings within each comparison (interruption ratios: (a) 0.5; (b) 0.7). Boxes explain what the highlights test: making a required change (a) and keeping a preserved field correct (b). Quotes retain original wording; [\ldots] marks omissions. Selected final fields are shown; old/new values are oracle values.}
\label{fig:revision-example}
\end{figure*}

\begin{table}[h]
\centering\small
\caption{RevGym-Test field diagnostics on valid outputs (\%). Chg. and Pres. denote accuracy on changed and preserved fields. Outdated denotes the rate of retaining outdated values in changed fields; Other covers all other changed-field errors, including missing fields. Pres. error is the error rate on preserved fields. Frozen and Own abbreviate Frozen Update and Own Update.}
\label{tab:fields}
\setlength{\tabcolsep}{2pt}
\begin{tabular*}{\columnwidth}{@{\extracolsep{\fill}}lrrrrr@{}}\toprule
\shortstack{Method /\\condition} & Chg. & Pres. & Outdated & Other & \shortstack{Pres.\\error} \\ \midrule
Base / Frozen & 69.15 & 90.60 & 10.25 & 20.60 & 9.40 \\
Direct-RL / Frozen & 73.76 & 91.47 & 9.47 & 16.77 & 8.53 \\
SO / Frozen & 76.93 & 91.51 & 7.00 & 16.07 & 8.49 \\
DO (ours) / Frozen & 78.82 & 92.12 & 6.08 & 15.11 & 7.88 \\
Direct-RL / Own & 76.32 & 93.62 & 10.24 & 13.44 & 6.38 \\
SO / Own & 79.43 & 93.99 & 6.80 & 13.78 & 6.01 \\
DO (ours) / Own & 82.27 & 94.90 & 6.44 & 11.29 & 5.10 \\
\bottomrule\end{tabular*}
\end{table}

Table~\ref{tab:fields} is computed on each model's valid outputs, whereas exact accuracy counts invalid outputs as failures. Validity is 99.58\% for both \texttt{SO} and \texttt{DO} and 96.71\% for \texttt{Direct-RL} on Frozen Update; on Own Update it is 99.08\%, 99.13\%, and 95.42\%, respectively. \texttt{DO}'s field-accuracy gains therefore accompany nearly unchanged output validity. On RevGym-Test Frozen Update, \texttt{DO} solves 342 responses that \texttt{SO} misses and misses 261 that \texttt{SO} solves, a net gain of 81 of 2,400; these responses are clustered within problems, which the problem-level bootstrap accounts for.

\paragraph{Qualitative errors.}
Manual inspection suggests three failure types. \emph{Edit localization}: a digit-sum update changed the input 6019 to 6013, but the continuation used 6039. \emph{State corruption}: an insertion-sort prefix lost one value and duplicated another, and continuations that trusted this state failed while those that rebuilt the array could succeed. \emph{Completion}: a matrix-chain continuation rebuilt the dimensions correctly but then used wrong indices. These examples motivate separate checks for applying the update, maintaining state, and finishing the computation. For scalar OMEGA answers there is no preserved field to observe.

\paragraph{Revision and preservation examples.} Figure~\ref{fig:revision-example} illustrates two failure modes under identical interrupted inputs within each case.
In the schedule, \texttt{SO} assigns an explicit job withdrawal to the wrong resource: it retains the affected schedule's old values and ultimately removes an unrelated job.
\texttt{DO} withdraws the specified job, updates its dependents, and preserves the other resource's schedule.
In the ledger, both models withdraw the correct event, but \texttt{SO} resets an unrelated account balance during recomputation, corrupting preserved fields and revised totals; \texttt{DO} retains that balance and updates all changed fields correctly.
These selected trajectories illustrate revision and preservation behavior; the aggregate comparisons in Section~\ref{sec:results} establish the performance differences.

\section{Reproducibility}
\label{app:reproducibility}
\subsection{Result aggregation and verification}
\label{app:result-verification}
The condition-specific metrics are recomputed by a script from per-problem correctness records; it checks unique problem--ratio keys, binary labels, fixed sample counts, and full triple enumeration. The OMEGA \texttt{Update Guidance} interval uses 10,000 family-stratified resamples with seed 20260929; the \texttt{Direct-RL} and \texttt{SO}--\texttt{DO} comparison intervals use the same scheme with seed 20261001 (5,000 problem-level resamples for RevGym-Test). The mean output lengths reported for the prompting and Restart comparisons are computed from \texttt{output\_tokens} in the corresponding evaluation records. Paired counts: on CLRS, \texttt{Update Guidance} fixes 282 and breaks 261 \texttt{Base} generations; on OMEGA, 202 and 188. Differences in the condition-specific tables are computed before rounding.
\texttt{SO} is evaluated at checkpoint 120 on RevGym-Test, CLRS, and OMEGA. The OMEGA results combine the original two attempts with two additional attempts per group. Raw-file hashes, unique rollout keys, matched Direct/Frozen prompts and original sampling seeds, group coverage, and missing Own histories are checked before aggregation. The \texttt{SO}--\texttt{DO} bootstrap retains all ratios and attempts of each resampled problem and divides summed group scores by the number of retained groups, preserving the exclusion of two unavailable \texttt{Base} histories in OMEGA.

Table~\ref{tab:prompt} reports Own Update accuracy for each trained model, using the same scores and gains over \texttt{Base} as Table~\ref{tab:arms}.
\texttt{Base} uses its Base Update result, and \texttt{Update Guidance} retains its \texttt{Base}-history scores and differences.
The Introduction compares \texttt{DO} with \texttt{Base} and the strongest evaluated baseline on each benchmark: \texttt{SO} on RevGym-Test and OMEGA, and \texttt{Direct-RL} on CLRS. These comparisons use the reported Own Update point estimates.
All Table~\ref{tab:prompt} values are displayed to two decimal places.
Confidence intervals in Results refer to the condition-specific comparisons.

\subsection{Resources and intended use}
\label{app:resources}
Our experiments use the reasoning checkpoint \href{https://huggingface.co/mistralai/Ministral-3-3B-Reasoning-2512}{Ministral-3-3B-Reasoning-2512} from Mistral AI and \href{https://huggingface.co/Qwen/Qwen3.5-4B}{Qwen3.5-4B} from the Qwen team.
Both model repositories distribute their weights under Apache-2.0.
Here, \texttt{Base} denotes the released checkpoint before our revision training.

Our transfer tasks adapt algorithmic families from CLRS \citep{velickovic2022clrs} and mathematical families from OMEGA \citep{sun2025omega} to include mid-reasoning updates.
The \href{https://github.com/google-deepmind/clrs}{official CLRS implementation} is licensed under Apache-2.0; the \href{https://github.com/sunblaze-ucb/omega}{official OMEGA repository} also declares Apache-2.0 in its README.
The \texttt{Update Guidance} instruction is a user-turn adaptation of the prompt from \citet{wu2026interruptible}, whose \href{https://github.com/dynamic-lm/interrupt-lrm}{official implementation} is licensed under Apache-2.0.
The adapted instruction is reproduced in Appendix~\ref{app:prompting}.
These upstream license statements identify the source resources; they do not assign a license to our new artifacts.

The training implementation uses \href{https://github.com/huggingface/trl}{TRL} and \href{https://github.com/vllm-project/vllm}{vLLM}, both distributed under Apache-2.0.
Appendix~\ref{app:optimization} records TRL 1.12.0 and vLLM 0.27.1 for the \texttt{SO} run, alongside its optimization settings and resumed execution layout.

Our generated tasks are intended for research on how models incorporate information updates while preserving unaffected results.
The account-balance and booking-schedule generators provide structured answers and executable reference solutions; their construction is described in Appendix~\ref{app:task-construction}.
Ledger-QA and PM-Bench inform the task design rather than supplying reused code, templates, or data (Appendix~\ref{app:task-construction}).
Section~\ref{sec:setup} and Appendix~\ref{app:training} document task coverage, data sizes, sampling settings, and the separation of training, calibration, and test problems.

\paragraph{Data and manual review.}
All task statements and user updates are programmatically generated in English and contain no real personal data.
The manual sample review described in Appendix~\ref{app:selection} was conducted by the authors; no external annotators or research participants were recruited.
The review concerned the generated problems and model responses, rather than data collected from human participants.

\paragraph{Code availability.}
Code for task generation, revision training, and evaluation, together with configurations for the main Ministral experiments, is available at \url{https://github.com/Kaiwen-CT/RevGym}.

\subsection{Experimental configuration and compute}
\label{app:compute-reporting}
\paragraph{Task and configuration selection.}
We compared candidate task designs using \texttt{Base} on development samples generated independently of the final test problems.
We selected account-balance and booking-schedule tasks because direct-solving accuracy and update accuracy showed a clear gap, with both task difficulty and the gap varying smoothly across difficulty settings.
The reward coefficients and training endpoint were fixed in advance.
For the main Ministral comparison, each model trains for one epoch over the 960 problems in RevGym-Train, corresponding to 120 steps with eight problems per step; we evaluate the resulting checkpoint 120.
The supporting Qwen experiment uses 1,920 problems and evaluates step 106.
Appendix~\ref{app:training} gives the reward coefficients, training configurations, and the scouting and confirmation procedure used to choose transfer difficulty before independent test generation.

\paragraph{Compute reporting.}
Appendix~\ref{app:training} reports training and evaluation hardware and generated training-token counts for \texttt{DO} and \texttt{Direct-RL}.
We estimate that a typical training run for one model takes approximately 10 hours on four NVIDIA B200 GPUs, or about 40 GPU-hours.
This estimate covers model training; data generation, development experiments, and evaluation are not included.

The reported confidence intervals describe variation over test problems for fixed checkpoints; Appendix~\ref{app:uncertainty} specifies the resampling units and procedure.

\subsection{AI assistance}
\label{app:ai-assistance}
OpenAI Codex and Anthropic Claude assisted manuscript drafting and editing.
Codex also assisted literature searches, LaTeX editing, and figure-generation code.
AI assistants were also used to implement functions from human-written specifications and to refactor manually written code.
The authors are responsible for the scientific claims, reported results, and final manuscript.

\end{document}